\documentclass{ametsocV6.1}
\makeatletter
\AtBeginDocument{\nolinenumbers}
\makeatother

\usepackage[breaklinks=true]{hyperref}
\hypersetup{
  colorlinks=true,
  linkcolor=black,
  citecolor=black,
  urlcolor=black
}
\usepackage{booktabs}
\usepackage{multirow}
\usepackage{float}
\usepackage{placeins}
\title{Improving AI forecasts through bias correction: Application to heatwaves}

\authors{Yan Xie,\aff{a}\correspondingauthor{Yan Xie, yan.xie-1@ou.edu} 
Amy McGovern,\aff{a} 
Ann Bostrom,\aff{b} 
Yuhan Rao\aff{c} 
}

\affiliation{\aff{a}{School of Meteorology, University of Oklahoma, Norman, OK, USA}\\
\aff{b}{Evans School of Public Policy and Governance, University of Washington, Seattle, WA, USA}\\
\aff{c}{Cooperative Institute for Satellite Earth System Studies, North Carolina State University, Asheville, NC, USA}\\
}

\abstract{Recent years have seen rapid advances in artificial intelligence (AI)-based weather prediction (AIWP). However, these models are trained on geophysical datasets that may contain systematic data biases, potentially limiting their ability to predict high-impact weather events such as heatwaves. This study investigates the impact of bias correction on AI-based forecasts of global heatwaves. Using quality-controlled surface observations as a reference, we identify and mitigate biases in gridded reanalyses of daily minimum and maximum surface temperatures. We then train a deep learning autoregressive model in two otherwise identical experiments with one using original reanalyses and the other using the bias-corrected training data. Results show that bias correction substantially improves the spatial, temporal, and inter-variable dependencies of surface temperatures. The deep learning model trained on bias-corrected data produces more accurate forecasts of heatwave occurrence and intensity globally, with forecasting improvements persisting into subseasonal-to-seasonal lead times. However, these improvements are spatially uneven and generally larger in regions with denser observational coverage. Bias correction also affects the deep learning model's internal representations and predictions of other variables. Our findings highlight the importance of detecting and correcting data biases in AIWP, as well as the need for complementary approaches to ensure that forecasting improvements from bias correction are more evenly distributed across regions.
}

\begin{document}

\maketitle

%
%
%
\statement
    Artificial intelligence is rapidly changing weather forecasting, but the data used to train artificial intelligence weather prediction models can contain systematic biases. This study investigates how correcting these data biases might affect the model output forecasts, using heatwave predictions as a test case. Results show that correcting temperature biases in the training data improves global forecasts of heatwave occurrence and intensity out to at least 60 days, potentially supporting earlier warnings and preparedness. It is also shown that correcting temperature biases affects how the model learns to represent other weather variables, revealing broader impacts of bias correction on improving the accuracy and reliability of artificial intelligence-based weather forecasts.

%
%

%








\section{Introduction}
In recent years, artificial intelligence-based weather prediction (AIWP) models have emerged as a new paradigm for weather forecasting, with their predictive skills comparable to or exceeding those of operational numerical weather prediction (NWP) models \citep{Pathak2022, Bi2023, Chen2023, Lam2023, Lang2024}. Compared to traditional NWP models, data-driven AIWP models generate forecasts in seconds while maintaining competitive accuracy at orders of magnitude lower computational cost \citep{Pathak2022, Lam2023}.  These substantial increases in computational efficiency and forecast skill have accelerated the development and application of AIWP models \citep{Price2025, Zhong2025}, making them increasingly important for next-generation weather forecasting \citep{Dueben2021, Frolov2025}.    

Despite these advances, studies have shown that state-of-the-art AIWP models appear to have limitations in forecasting extreme weather events \citep{Kent2025, Sun2025, Camps-Valls2026, Zhang2026} including heatwaves \citep{Pasche2025}. Heatwaves are sustained periods of unusually high temperatures \citep{Perkins2013} and are one of the most hazardous extreme weather events \citep{Mora2017, Tuholske2021, White2023}. Their increasing frequency, intensity, and duration in recent decades \citep{Perkins2012, PerkinsKirkpatrick2020} have further amplified their environmental and societal impacts, highlighting the growing need for reliable early warnings for heatwaves.

The limitations of AIWP models in forecasting heatwaves likely stem from their data-driven nature \citep{Otto2020, Sun2025, Zhang2026}. Unlike NWP models, which explicitly simulate atmospheric evolution based on physical laws, AIWP models learn atmospheric dynamics and interactions directly from the training data. Their forecast performance therefore depends strongly on the quality of the training data used for model development \citep{Liang2022, Furtado2026, Mozaffari2026}, with biases in the training data playing a particularly important role for AIWP models \citep{McGovern2024, Landsberg2026}.

Data biases can arise from multiple sources throughout the development of weather prediction systems \citep{Bostrom2024,McGovern2024}, but their influence may differ fundamentally between NWP and AIWP models. In NWP, biases in observational or analysis data primarily affect forecasts through model initialization, while forecast errors at longer lead times are increasingly influenced by imperfections in model dynamics and physical parameterization schemes \citep{Kalnay2003, Bannister2017}. In AIWP models, however, data biases can influence not only the initial conditions but also the model itself through the training process. Systematic biases present in the training data may become embedded in the learned model representations and subsequently propagate into forecasts \citep{Torralba2011, Geirhos2018}. This data dependence makes detecting and correcting data biases essential for improving the accuracy and reliability of AIWP forecasts.

AIWP models are commonly trained and evaluated using atmospheric reanalysis datasets such as ERA5 \citep{Pathak2022, Bi2023, Chen2023, Lam2023, Lang2024, McTaggartCowan2026}, which provide globally gridded, temporally continuous geophysical fields suitable for data-driven model development \citep{Hersbach2020}. However, reanalysis data are not bias-free. In fact, they are produced by combining diverse observations with NWP models via data assimilation and are therefore affected by uncertainties from observational limitations and model deficiencies \citep{Kalnay1996, Dee2005, Gelaro2017, Hersbach2020}. Recent studies have identified biases in ERA5 reanalysis products of key meteorological variables including surface temperature, precipitation, and atmospheric thermodynamic profiles \citep{Lavers2022, McNicholl2022, Wei2025}. Differences between ERA5 and station observations can also stem from how temperature is represented in the model versus measured at stations, such as mismatches between station elevation and model orography \citep{GarzaGiron2024} and variations in thermometer height, which may range from 1.25 to 2~m above ground according to WMO guidelines \citep{WMO2024}.\footnote{Forecasters at the European Centre for Medium-Range Weather Forecasts (ECMWF) have noted discontinuities along some national borders in 2-m temperature forecast biases over Europe during summer 2026, which may partly reflect differences in thermometer height among national observing networks (Tim Hewson, ECMWF, 8 October 2026, personal communication).}

Although the importance of training data for developing AIWP models is well recognized \citep{Dueben2018, Liang2022, McGovern2022}, the influence of potential reanalysis data biases on AIWP models has received comparatively little attention. AIWP model evaluations commonly rely on the same reanalysis datasets used for model training \citep{Bi2023, Lam2023, Gupta2026}, making it difficult to disentangle the influence of potential data biases. As a result, whether and to what extent the biases in reanalysis datasets may affect AIWP model forecasts remains poorly understood.

In this study, we investigate the influence of data biases in the training data on AIWP development and performance, using heatwave forecasting as a real-world application. By detecting and correcting biases in reanalysis data against observational data, we examine how bias correction can affect the accuracy and reliability of AIWP heatwave forecasts. We further assess how bias correction affects the model representation of atmospheric variables, providing insights into how data biases can propagate through the multivariate relationships learned by AIWP models. Together, these analyses highlight the need for bias-aware training data in AIWP model development and demonstrate the potential of bias correction to improve forecasts of extreme weather events such as heatwaves.

\section{Data and Methods}
 
 \subsection{ERA5 reanalysis data}
 The European Centre for Medium-Range Weather Forecasts (ECMWF) ERA5 global reanalysis data \citep{Hersbach2020} at $0.25^{\circ} \times 0.25^{\circ}$ latitude-longitude resolution over the period 1980 to 2025 were used as the control data for training. Daily maximum (TMAX) and minimum (TMIN) 2-m air temperatures were derived from hourly ERA5 reanalysis data. Daily mean ERA5 reanalysis data on surface and atmospheric pressure levels used to develop the AIWP model are listed in Table~\ref{tab:model_variables}.
 
 \subsection{GHCNd observations}
 To evaluate and correct biases in 2-m air temperature extremes, we used in-situ measurements from the Global Historical Climatology Network daily (GHCNd) dataset maintained by the NOAA National Centers for Environmental Information (NCEI). The GHCNd provides quality-controlled daily observations of key meteorological variables from land-based stations worldwide, integrating multiple national and international monitoring networks \citep{Menne2012}. In this study, we used GHCNd stations with at least two years of available records for both daily maximum and minimum 2-m air temperature during 1980--2025. A total of 30,269 stations that satisfy the criteria are included in the analysis (Fig.~\ref{fig:GHCNd}). GHCNd TMAX and TMIN are taken as the reference to evaluate and correct biases.
 
 \subsection{Align temporal and spatial coordinates}
    \subsubsection{Align time zones}
    One caveat when comparing ERA5 and GHCNd daily extreme temperatures is the different definitions of a “day” between the two datasets. ERA5 reanalysis is referenced to a UTC+00 time coordinate, whereas some GHCNd stations report TMAX and TMIN based on local observation times ranging from early morning to midnight. Consequently, the reported daily extremes may represent different 24-hour accumulation periods due to (1) local-to-UTC time zone offsets and (2) differences between reported times and typical times when TMAX and TMIN occur, i.e., local early morning and afternoon. For example, at stations reporting at 0800 local time, the reported TMAX actually corresponds to the previous day’s maximum. Therefore, the dates assigned to GHCNd TMAX and TMIN records were adjusted according to the station reporting times and time zone offsets to ensure consistency of observations with ERA5 time coordinate. 
    
    \subsubsection{Residual kriging}
    GHCNd observations are from unevenly distributed stations, while ERA5 reanalysis is provided on regular $0.25^{\circ}$ latitude-longitude grids. To facilitate bias evaluation and correction, we interpolated GHCNd observations onto the ERA5 grids using residual kriging \citep{WuLi2013}. Residual kriging extends ordinary kriging \citep{matheron1963} by first representing the large-scale temperature field as a function of geographic location and topography via multivariate regression, and then applying ordinary kriging to the residuals to preserve local-scale variability. Following \citet{WuLi2013}, the large-scale field was modeled using polynomial functions of latitude, longitude, and elevation. Because the large-scale field includes a linear elevation term as a predictor, elevation-dependent temperature differences between GHCNd stations and the corresponding ERA5 grid cells are represented through the empirically fitted elevation dependence, without requiring a separate elevation correction based on an assumed lapse rate. Residual kriging was applied separately for TMAX and TMIN fields at $5^{\circ} \times 5^{\circ}$ tile centers using station observations within a 600-km search radius (Fig.~\ref{fig:GHCNd}). The interpolation was performed daily during the study period to account for variations in the spatial autocorrelation of temperature residuals. In addition to interpolated temperatures, kriging also provides estimates of interpolation uncertainty, which generally increase in regions with sparse GHCNd observations. These kriging uncertainties were used to assess the statistical significance of biases between ERA5 reanalysis and GHCNd observations.
 
 \subsection{Bias correction}
 Five bias correction methods were applied to reanalysis data over 2000--2025, including the Cumulative Distribution Function-Transform \citep[CDF-t;][]{Michelangeli2009}, Empirical Copula Bias Correction \citep[EC-BC;][]{VracFriederichs2015}, Rank Resampling for Distributions and Dependences \citep[R2D2;][]{Vrac2018}, N-dimensional Multivariate Quantile Mapping Bias Correction \citep[MBCn;][]{Cannon2018}, and Time-Shifted Multivariate Bias Correction \citep[TSMBC;][]{Robin2021}. The methods were chosen to form a hierarchy of increasing complexity in the statistical properties they correct: (i) the marginal distribution of each variable, (ii) the inter-variable dependence between TMAX and TMIN, and (iii) temporal dependence, as shown in Table~\ref{tab:bcmethods}. Since the AIWP model learns from sequences of correlated daily fields, a physically consistent TMAX--TMIN relationship and realistic daily persistence are as important as unbiased marginal distributions. All five methods are distribution-based, nonparametric approaches widely used in geophysical applications, allowing for direct comparison.
 
 CDF-t serves as a benchmark and corrects only the marginal distribution of target variables separately, leaving the inter-variable and temporal dependence unchanged \citep{Michelangeli2009}. EC-BC and R2D2 first correct the marginal distributions and then adjust inter-variable dependence by reordering the corrected values according to a reference rank structure, with R2D2 also accounting for multiple realizations from random sampling \citep{VracFriederichs2015,Vrac2018}. MBCn corrects marginal distributions and inter-variable dependence simultaneously through iterative random rotations and quantile mapping \citep{Cannon2018}. As applied in this study, TSMBC extends MBCn by including time-lagged copies of the variables as additional dimensions so that lagged temporal dependence is corrected explicitly \citep{Robin2021}. Full formulations of each method are provided in the Appendix.

\begin{table*}[t]
\caption{Bias correction methods evaluated in this study. A check mark (\checkmark) indicates that the method corrects the listed data distribution or dependence, and a dash (--) indicates that the method does not explicitly correct that distribution or dependence (this may change indirectly, see section~\ref{sec:results}\ref{sec:bceval}). Run time is the approximate time to correct daily TMAX and TMIN over 2000--2025 for the full domain, using 24 parallel jobs with 4 CPU cores each
on Intel Haswell nodes.}
\label{tab:bcmethods}
\centering
\begin{tabular}{l c c c c}
\hline
Method & Marginal & Inter-variable & Temporal & Approx.\ run \\
       & distributions & dependence & dependence & time (h) \\
\hline
CDF-t     & \checkmark & --         & --         & 3  \\
EC-BC  & \checkmark & \checkmark & --         & 3  \\
R2D2             & \checkmark & \checkmark & --         & 10 \\
MBCn           & \checkmark & \checkmark & --         & 22 \\
TSMBC        & \checkmark & \checkmark & \checkmark & 36 \\
\hline
\end{tabular}
\end{table*}
 
 Multi-year seasonal cycles were calculated separately from ERA5 and GHCNd. Bias correction was conducted grid-wise on seasonal anomalies (MAM, JJA, SON, DJF) to focus the correction on temperature biases rather than seasonal contrasts. The GHCNd seasonal cycle was subsequently added to the corrected ERA5 anomalies to preserve the observed seasonality. To ensure physical consistency of daily $\text{TMAX} \geq \text{TMIN}$, we applied a logarithmic transformation to the daily temperature range during bias correction and later reconstructed the temperature extrema.
 
 \subsection{AIWP model development}
 The AI-based weather prediction models were developed using the NSF NCAR Community Research Earth Digital Intelligent Twin (CREDIT) platform \citep{Schreck2025}. The model architecture follows the NCAR CREDIT flagship model, WXFormer, consisting of CrossFormer-based encoding layers and hierarchical transpose-convolution decoding layers with U-Net-style skip connections \citep{Ronneberger2015,Wang2022,Schreck2025}. The CrossFormer backbone enables computationally efficient representation of local and global spatiotemporal features through its cross-scale attention mechanisms \citep{Wang2022}. The model architecture is shown in Fig.~\ref{fig:modelarchi}. Atmospheric and surface variables used to develop the WXFormer models are summarized in Table~\ref{tab:model_variables}.
 
 The model is trained by minimizing a loss that combines a latitude-weighted mean squared error (MSE) with a power spectrum penalty, which encourages the predicted fields to retain realistic small-scale variability rather than becoming overly smooth:
 \begin{equation}
  \mathcal{L} = \mathcal{L}_{\mathrm{MSE}} + \gamma\,\mathcal{L}_{\mathrm{PSD}},
  \qquad \gamma = 0.1,
  \label{eq:loss}
\end{equation}
where
\begin{equation}
  \mathcal{L}_{\mathrm{MSE}} ={} \frac{1}{N_v}\sum_{v=1}^{N_v}
    \frac{1}{B\,T\,N_\phi N_\lambda}\sum_{b,t,i,j} w_i
    \big(\hat y_{b,v,t,i,j}-y_{b,v,t,i,j}\big)^2, w_i ={} \frac{\cos\phi_i}{\overline{\cos\phi}}.
  \label{eq:mse}
\end{equation}
Here $\hat y$ is the prediction, $y$ the training target, $v$ indexes variables
and levels, $b$ the batch, $t$ time, and $i,j$ latitude $\phi$ and longitude
$\lambda$. The zonal power spectrum at latitude index $i$ is
\begin{equation}
  P_{v,i}(\kappa) = c_\kappa \Big|\frac{1}{N_\lambda}\sum_{j=0}^{N_\lambda-1}
    y_{v,i,j}\, e^{-2\pi \mathrm{i}\,\kappa j/N_\lambda}\Big|^2,
  \qquad c_0 = 1,\; c_{\kappa\ge 1} = 2,
  \label{eq:psd}
\end{equation}
and the spectral term is
\begin{equation}
  \begin{split}
  \mathcal{L}_{\mathrm{PSD}} ={}& \frac{1}{B\,N_v\,T}\sum_{b,v,t}
    \frac{1}{|\mathcal{K}|}\sum_{\kappa\in\mathcal{K}}\sum_{i=1}^{N_\phi}
    \frac{w_i}{\sum_{i'}w_{i'}} \\
  &\times\Big[\ln\!\big(\hat P_{v,i}(\kappa)+\varepsilon\big)
    -\ln\!\big(P_{v,i}(\kappa)+\varepsilon\big)\Big]^2,
  \end{split}
  \label{eq:lpsd}
\end{equation}
with $\mathcal{K}=\{\kappa_0,\dots,N_\lambda/2\}$, $\kappa_0=20$, and
$\varepsilon=10^{-8}$. To improve physical consistency, a global mass conservation constraint provided by CREDIT \citep{Sha2025} was also incorporated into model training. Hyperparameters were tuned with Optuna \citep{akiba2019} using the Tree-structured Parzen Estimator sampler \citep{bergstra2011}. A total of 48 trials were run, the first 10 sampled randomly, with the
validation loss as the objective to minimize. The search space and selected values are listed in Table~\ref{tab:hyperparams}.

 We conducted a control and an experimental run to evaluate the impacts of data biases on AI weather forecasts.  One model was trained using the original ERA5 reanalysis, while the other used the same training data except that daily TMAX and TMIN were bias-corrected. Data were split sequentially into training (2000--2017), validation (2018--2019), and testing (2020--2025) periods. Both models were pretrained for 10 epochs, followed by 50 epochs of 3-day forecast training, and showed similar convergence behavior. The model performance for forecasting daily temperature extrema and heatwaves was evaluated against the kriged GHCNd observations. 
 
 \subsection{Heatwave detection}
 Daytime (nighttime) heatwaves were identified when daily TMAX (TMIN) at each grid cell exceeded its calendar-day threshold for at least three consecutive days, following previous studies \citep{Thomas2020,Wu2023}. For each calendar day, the threshold was defined as the 90th percentile of daily TMAX (TMIN) values within a 15-day window centered on that day ($-7$ to $+7$ days) over the 1980--2019 reference period. Compound heatwaves were detected when both daily TMAX and TMIN exceeded their respective thresholds for at least three consecutive days. In addition to heatwave frequency and duration, cumulative heat that represents the excess heat stress was also evaluated. Cumulative heat is defined as the sum of temperature exceedances above the 90th percentile thresholds across all heatwave days, and the average heatwave intensity as the mean exceedance per heatwave day \citep{PerkinsKirkpatrick2020}:
    \begin{equation}
      \mathrm{CH} = \sum_{d \in \mathcal{H}} \left( T_d - T_{90,d} \right),
      \qquad
      I = \frac{\mathrm{CH}}{N_{\mathcal{H}}},
      \label{eq:heatintensity}
    \end{equation}
 where $\mathcal{H}$ is the set of heatwave days at a grid cell over the evaluation period (2020--2025), $N_{\mathcal{H}}$ is the number of heatwave days, $T_d$ is daily TMAX (TMIN) for daytime (nighttime) heatwaves, and $T_{90,d}$ is the corresponding calendar-day 90th percentile threshold. For compound heatwaves, CH and $I$ are computed separately for TMAX and TMIN.
 
 \subsection{Centered kernel alignment}
 To assess how data biases may affect the model's internal representations, we used Centered Kernel Alignment \citep[CKA;][]{Kornblith2019} to quantify the similarity of neural network activations between models trained on the original and bias-corrected datasets. Compared to raw model parameters, CKA provides more reliable estimates of representational difference because it remains invariant to transformations such as channel permutation and isotropic scaling \citep{Li2015, Kornblith2019}. Both models trained using original and bias-corrected datasets were run on an identical set of 500 input snapshots randomly selected from the 2020-2025 testing dataset. The choice of 500 samples was supported by a sensitivity analysis which showed consistent results across sample sizes of 100, 200, 500, and 1000. CKA was computed between the corresponding model activations at each encoder and decoder layer and then averaged across the sample set. For each input snapshot, the activations of a layer with $C$ channels on an $H \times W$ spatial grid are reshaped into a matrix
$\mathbf{X} \in \mathbb{R}^{n \times C}$, treating each spatial location as a
sample. For activation matrices
$\mathbf{X}$ and $\mathbf{Y}$ from the two models, with each channel centered
to zero mean, linear CKA is
\begin{equation}
  \mathrm{CKA}(\mathbf{X}, \mathbf{Y}) =
  \frac{\left\| \mathbf{Y}^{\top} \mathbf{X} \right\|_F^2}
       {\left\| \mathbf{X}^{\top} \mathbf{X} \right\|_F \,
        \left\| \mathbf{Y}^{\top} \mathbf{Y} \right\|_F},
\end{equation}
where $\| \cdot \|_F$ is the Frobenius norm \citep{HornJohnson2012}. To complement this internal representation analysis, root-mean-square error (RMSE) between the two models’ output predictions for each forecast variable was also evaluated over the same samples. RMSE values were normalized by each variable’s variability to enable comparison across forecast variables. Both CKA and normalized RMSE were evaluated for forecasts at a 1-day lead time.

\section{Results}
\label{sec:results}
\subsection{Biases in surface temperature daily extremes}
\begin{figure}[!htbp]
 \centering
  \noindent\includegraphics[width=33pc,angle=0]{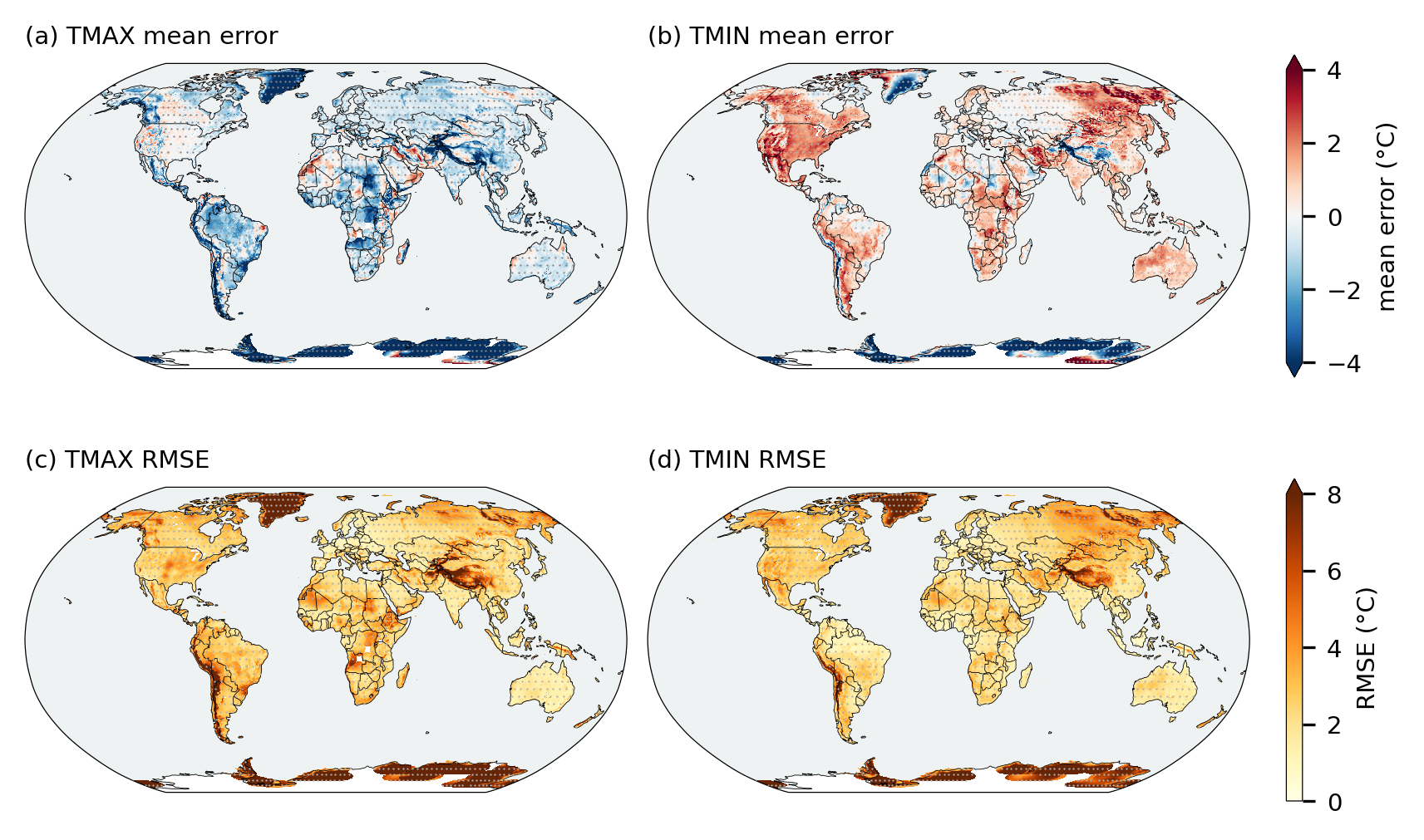}\\
  \caption{Mean error between ERA5 reanalysis and kriged GHCNd observations, calculated at each grid point and averaged over 1980--2025 for (a) daily maximum surface temperature (TMAX) and (b) daily minimum surface temperature (TMIN) across global land areas. Panels (c) and (d) show the corresponding root-mean-square error (RMSE) for TMAX and TMIN, respectively. Stippling indicates regions where mean error or RMSE is significantly larger than the corresponding kriging uncertainty at 95\% confidence level. Blank areas indicate regions with fewer than four stations within a 600 km search radius. This threshold was empirically determined to ensure stable kriging interpolation.}
  \label{fig:biasmap}
\end{figure}

Daily maximum (TMAX) and minimum (TMIN) 2-m air temperatures are key variables used to detect and characterize heatwaves. Comparison of ERA5 reanalysis with interpolated GHCNd observations over 1980--2025 shows substantial biases in daily TMAX and TMIN across global land areas (Fig.~\ref{fig:biasmap}). These biases show strong spatial heterogeneity with distinct spatial patterns for TMAX and TMIN. Overall, the magnitude of daily surface temperature extremes is underestimated in ERA5 reanalysis. Grid-wise mean errors averaged over the 46 years show cool biases in daily TMAX and warm biases in daily TMIN, which indicates reduced diurnal temperature ranges in ERA5 reanalysis relative to observations.

The most pronounced biases occur in high-elevation regions with sparse station coverage, including Greenland, the Tibetan Plateau, the Andes, and Antarctica. Since temperature varies strongly with elevation, these large differences could be associated with kriged observations over complex terrain. However, elevation is explicitly incorporated as an independent variable in the kriging process to account for the approximately linear dependence of temperature on altitude. Moreover, the Rocky Mountains region does not exhibit distinctly large biases despite its high elevation. Therefore, stronger biases over high-elevation regions except the Rocky Mountains are likely related to sparse station networks. Station density affects the uncertainty of the kriging-based estimates, with larger uncertainties for regions with fewer stations. Despite the limited number of stations, biases over 1980--2025 in these high-elevation regions are significantly larger than the corresponding kriging uncertainties at the 95\% confidence level.

 \FloatBarrier

The mean error evaluates the direction and average magnitude of the distributional differences between ERA5 reanalysis and interpolated GHCNd observations (Fig.~\ref{fig:biasmap}a, b), while RMSE characterizes the overall magnitude of deviation. The spatial patterns of RMSE resemble those of the mean error but are generally smoother (Fig.~\ref{fig:biasmap}c, d). This difference is likely because RMSE reflects the combined effect of distributional shift and discrepancies in temporal variability, with the latter term being more spatially coherent over large areas. In some regions, RMSE values are noticeably larger than the magnitude of the corresponding mean errors, such as TMAX over the eastern United States (Fig.~\ref{fig:biasmap}a, c), and TMIN over the eastern Canadian Arctic (Fig.~\ref{fig:biasmap}b, d). This suggests that reanalysis biases in these regions may involve not only an average distributional shift but also discrepancies in the temporal structure.

 \begin{figure}[!htbp]
 \centering
  \noindent\includegraphics[width=33pc,angle=0]{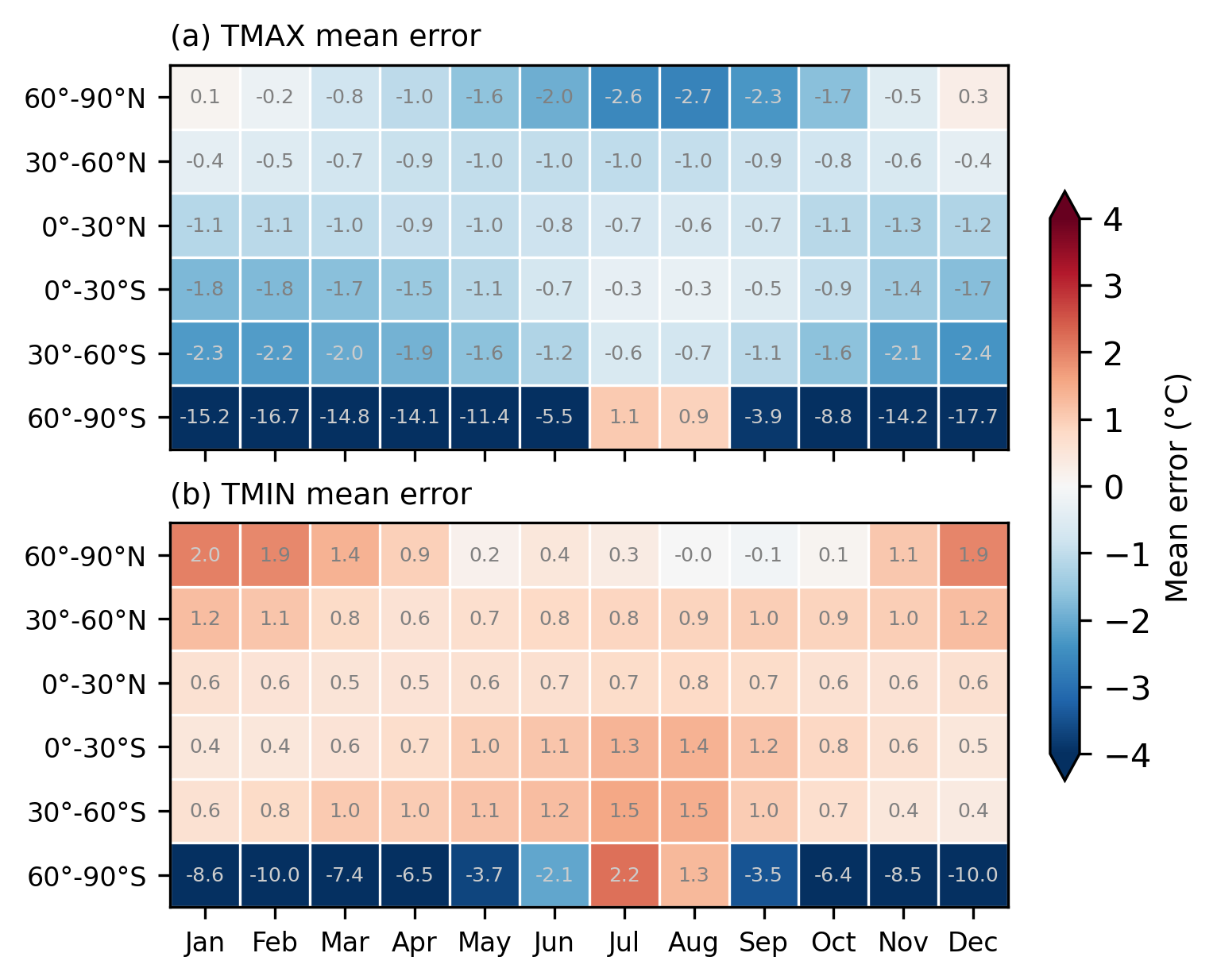}\\
  \caption{Monthly mean errors between ERA5 reanalysis and kriged GHCNd observations for (a) TMAX and (b) TMIN, averaged over land areas within each latitude band, with grid cells weighted by area. The mean error values are annotated in each box. Blue shading indicates underestimation by ERA5 relative to the kriged observations, while red shading indicates overestimation.}
  \label{fig:biaschart}
\end{figure}
 \FloatBarrier

Monthly mean errors averaged over 1980--2025 within latitude bands show seasonal variations in the biases (Fig.~\ref{fig:biaschart}). In the Northern Hemisphere, cool biases in daily TMAX become more pronounced during June through September at mid- to high-latitudes (Fig.~\ref{fig:biaschart}a), and warm biases in daily TMIN intensify in December, January and February (Fig.~\ref{fig:biaschart}b). A similar seasonal contrast is also evident at low- to mid-latitudes in the Southern Hemisphere. Together, these patterns suggest that the biases are stronger during the seasons when TMAX and TMIN approach their respective annual extremes. Seasonal variations in mean error are relatively mild in Northern Hemisphere low latitudes. Antarctica exhibits a different bias pattern from the other latitude bands, with much stronger seasonal mean errors and consistent bias signs between TMAX and TMIN. Both variables show moderate warm biases during winter but strong cool biases throughout the rest of the year, with the cool biases generally larger for TMAX than for TMIN. However, given the sparse GHCNd station coverage in Antarctica, these strong biases may not be representative of the continent as a whole.

\subsection{Evaluation of bias correction methods}
\label{sec:bceval}
\begin{figure}[!htbp]
 \centering
  \noindent\includegraphics[width=33pc,angle=0]{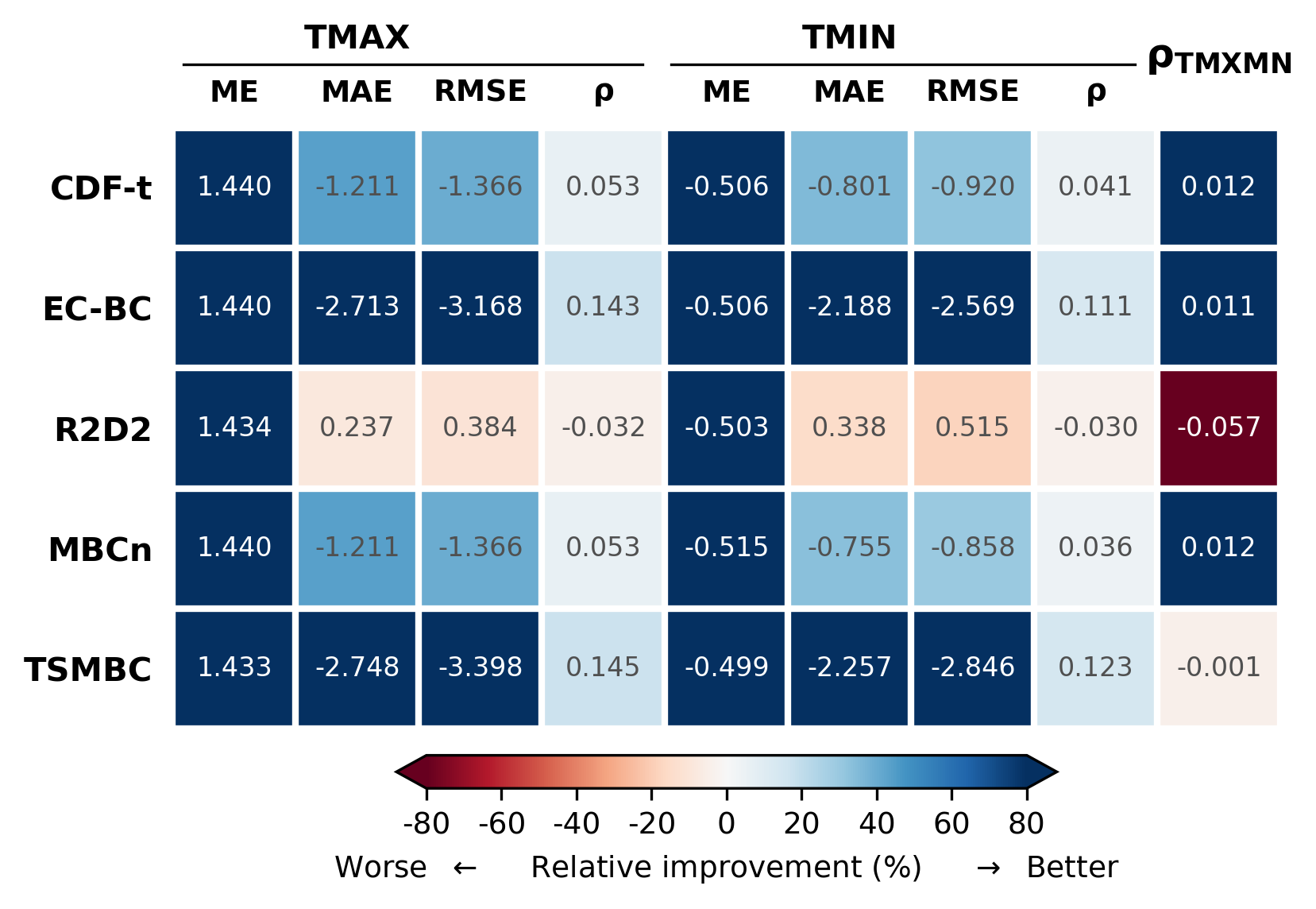}\\
  \caption{Comparison of five bias correction methods on reducing the discrepancies between ERA5 reanalysis and kriged GHCNd observations. Performance is evaluated using area-weighted global land averages of mean error (ME), mean absolute error (MAE), root-mean-square error (RMSE), correlation coefficient ($\rho$) between corrected and reference data, and the inter-variable correlation between TMAX and TMIN ($\rho_{\mathrm{TMXMN}}$). The values annotated in each box indicate changes in these metrics after bias correction relative to the original ERA5 reanalysis. Interpretation of the sign depends on the metric. Changes in inter-variable dependence ($\rho_{\mathrm{TMXMN}}$) indicate whether bias correction brings the TMAX-TMIN correlation closer to that of the observations. Box shades refer to the direction of performance changes independently of the annotated value sign. Blue shading indicates improvement relative to the original ERA5 reanalysis, while red shading refers to degradation after bias correction. For TMAX, MBCn preserves the temporal ordering of the quantile-mapped values, so its values are identical to those of CDF-t.}
  \label{fig:biascomp}
\end{figure}

The performance of the five bias correction methods is evaluated based on how effectively they reduce the discrepancies between the reanalysis and observations (Fig.~\ref{fig:biascomp}). Interpretation of annotated value signs depends on the metric. For TMAX, increases in mean error indicate a shift toward more positive errors and thus a mitigation of the underestimation of TMAX in the original ERA5 reanalysis, and vice versa for TMIN. While decreases in MAE or RMSE indicate reduced deviations from the observations. Overall, CDF-t, EC-BC, MBCn and TSMBC reduce biases across nearly all metrics (Fig.~\ref{fig:biascomp}), including systematic bias (ME), error magnitude (MAE and RMSE), temporal consistency with observations ($\rho$), and the TMAX-TMIN relationship ($\rho_{\mathrm{TMXMN}}$). R2D2 reduces ME comparably to the other methods but performs worse in $\rho$, MAE, and RMSE, likely because the random sampling used to reconstruct data sequences disrupts their temporal structure. Although only TSMBC explicitly addresses temporal dependence, CDF-t, EC-BC, and MBCn also improve temporal consistency to different extents, which suggests that correcting marginal distributions can indirectly improve the temporal consistency.

Among the five methods, EC-BC shows the best overall performance with substantial reductions in ME, MAE, and RMSE for both TMAX and TMIN. TSMBC achieves slightly larger reductions and the largest improvements in $\rho$ for TMAX and TMIN, likely due to its explicit correction of lag-1 temporal dependence, but does not improve $\rho_{\mathrm{TMXMN}}$. CDF-t and MBCn perform comparably across all metrics, although MBCn requires more than 7 times the run time of CDF-t (Table~\ref{tab:bcmethods}). Similarly, TSMBC requires about 12 times the run time of EC-BC.  This result indicates that enhanced methodological complexity does not necessarily produce proportional improvements in performance. However, the effectiveness of a bias correction method depends more on how well it targets the data biases. Due to its performance (Fig.~\ref{fig:biascomp}) and computational efficiency, we use EC-BC to correct daily TMAX and TMIN biases before training the AIWP model.

 \FloatBarrier

\begin{figure}[!htbp]
 \centering
  \noindent\includegraphics[width=33pc,angle=0]{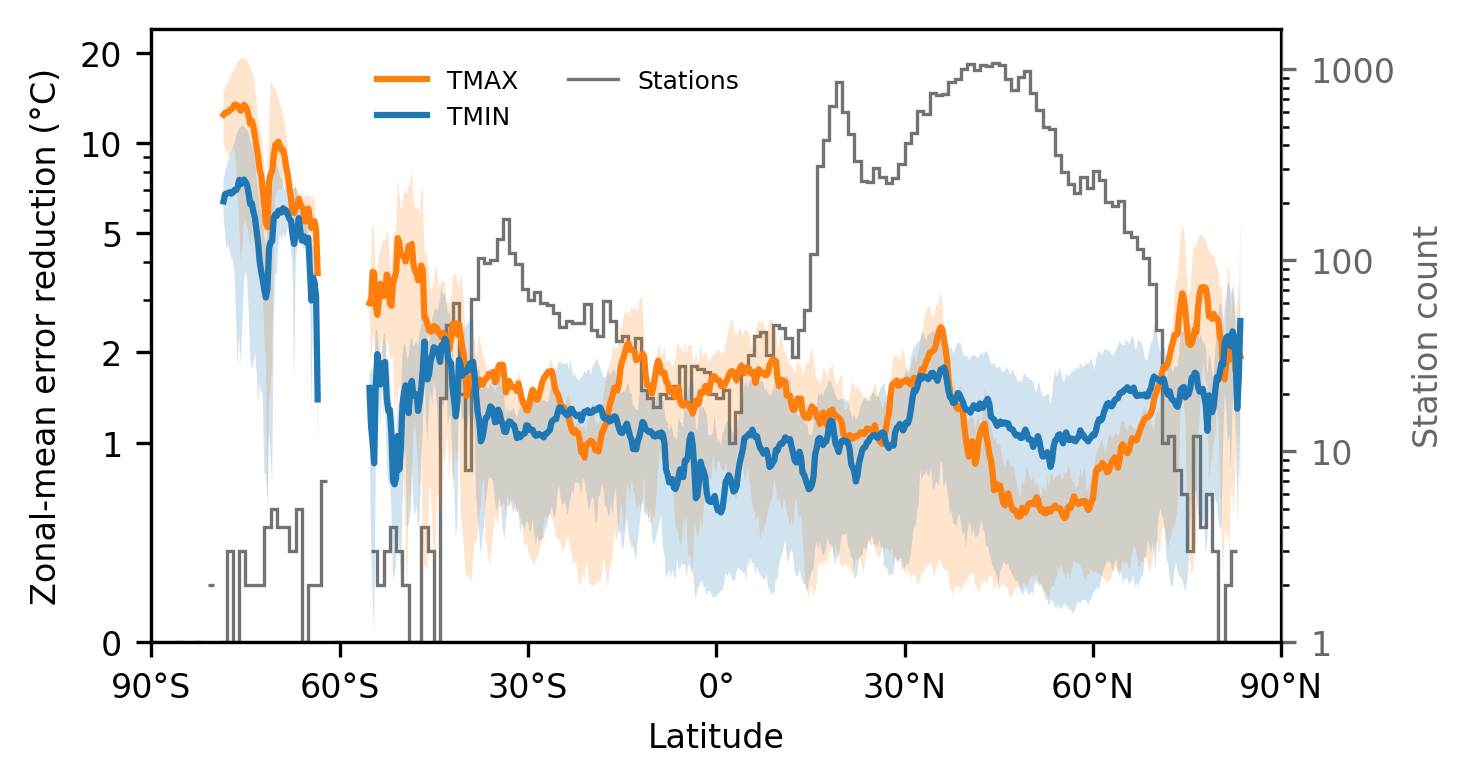}\\
  \caption{Zonal-mean reductions in the mean error (ME) of daily TMAX and TMIN after EC-BC bias correction (left axis), defined as $-\mathrm{sign}(\mathrm{ME}_{\mathrm{og}})\,(\mathrm{ME}_{\mathrm{bc}} - \mathrm{ME}_{\mathrm{og}})$, where $\mathrm{ME}_{\mathrm{og}}$ and $\mathrm{ME}_{\mathrm{bc}}$ are the ME of the original and bias-corrected ERA5 relative to kriged GHCNd. Positive (negative) values indicate that bias correction mitigates (amplifies) the original bias. Lines show the mean value across land grid cells at each latitude, and shading shows the interquartile range. The gray line shows the number of GHCNd stations at each latitude (right axis).}
  \label{fig:zonalME}
\end{figure}

The magnitude of EC-BC improvements varies strongly with latitude (Fig.~\ref{fig:zonalME}). The largest reductions in ME occur over Antarctica, followed by the southern mid-latitudes and the high northern latitudes. In contrast, improvements are smaller over the tropics and subtropics, and smallest over the northern mid-latitudes. TMAX generally improves more than TMIN, except in the northern mid-latitudes. The latitudinal pattern broadly corresponds to the distribution of GHCNd stations, with the largest improvements occurring in regions with sparse station coverage and the smallest where stations are most densely distributed. The estimated improvements are subject to greater uncertainty in regions with sparse observational coverage, which is consistent with results in \citet{Rao2018} that shows larger discrepancies among gridded land surface air temperature datasets in sparsely observed regions.

 \FloatBarrier

\subsection{Impact of bias correction on AI-based heatwave forecasts}
\begin{figure}[!htbp]
 \centering
  \noindent\includegraphics[width=33pc,angle=0]{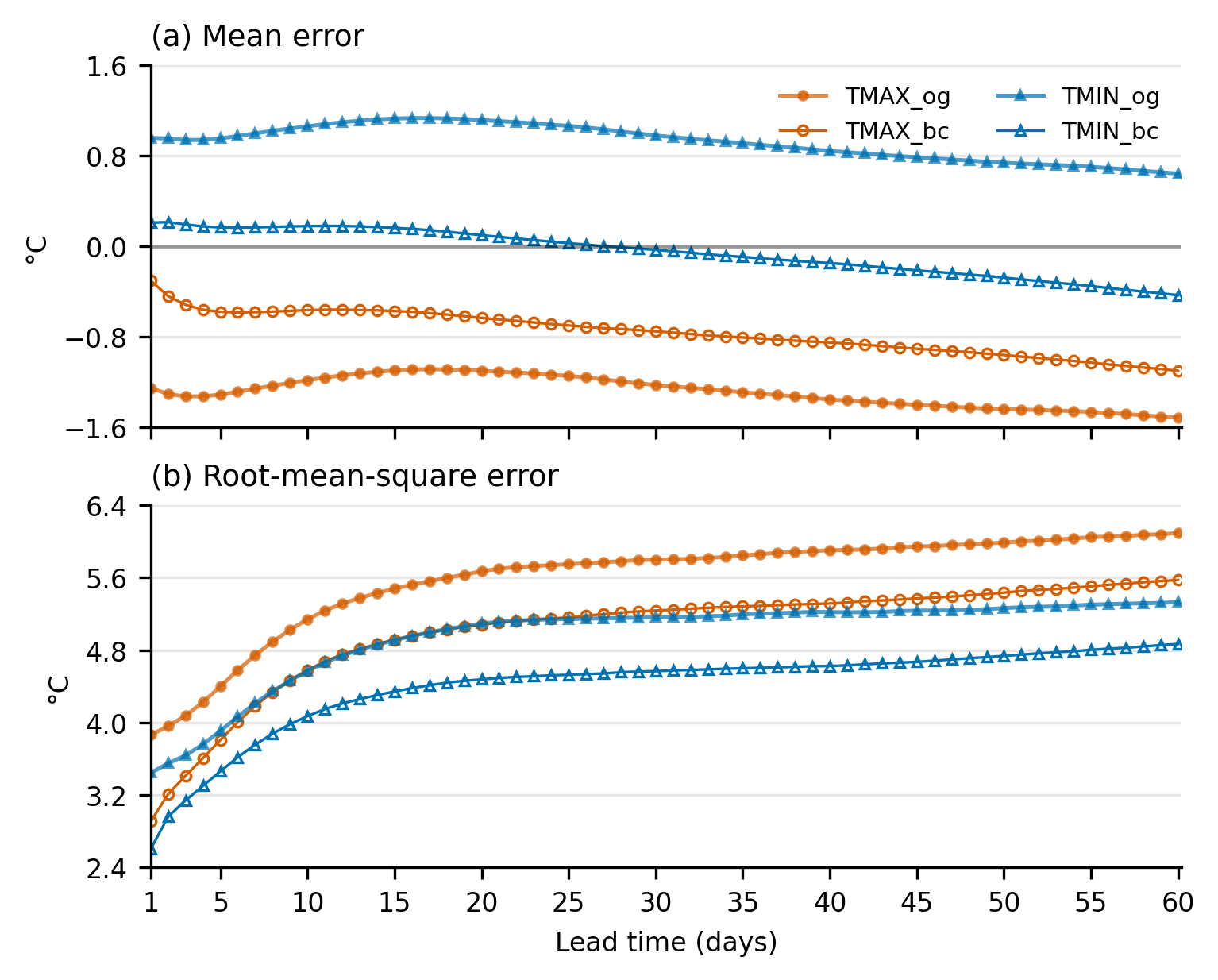}\\
  \caption{(a) Area-weighted mean error in WXFormer forecasts of daily TMAX and TMIN over global land as a function of forecast lead time. Filled markers refer to forecast errors of WXFormer model trained on the original ERA5 reanalysis. Open markers denote the WXFormer trained using reanalysis with bias-corrected TMAX and TMIN. (b) As in (a), but for RMSE.}
  \label{fig:forecastTMXMN}
\end{figure}

Results show that the EC-BC bias correction improves the accuracy of WXFormer forecasts for daily TMAX and TMIN, two key variables for characterizing heatwaves. Additionally, these improvements persist through a forecast lead time of 60 days (Fig.~\ref{fig:forecastTMXMN}). For TMAX, training the model using bias-corrected data mitigates the cool bias by approximately $0.8^{\circ}\text{C}$ at lead time of 1--3 days. For TMIN, the model trained on bias-corrected data mitigates the warm bias in forecasts by around $0.8^{\circ}\text{C}$ on average over the global land. This improvement is most pronounced at lead times around 25 days, when the mean error in TMIN forecasts approaches zero. The magnitude of this improvement gradually decreases with increasing lead time but remains around $0.4^{\circ}\text{C}$ at longer lead times. The benefits of bias correction are also evident in the overall magnitude of forecast deviations (Fig.~\ref{fig:forecastTMXMN}b). The WXFormer model trained on bias-corrected data consistently reduces the deviation by $0.9^{\circ}\text{C}$ at day 1 and $0.5^{\circ}\text{C}$ at day 60  compared to the same model trained on original reanalysis data. 

 \FloatBarrier

\begin{figure}[!htbp]
 \centering
  \noindent\includegraphics[width=33pc,angle=0]{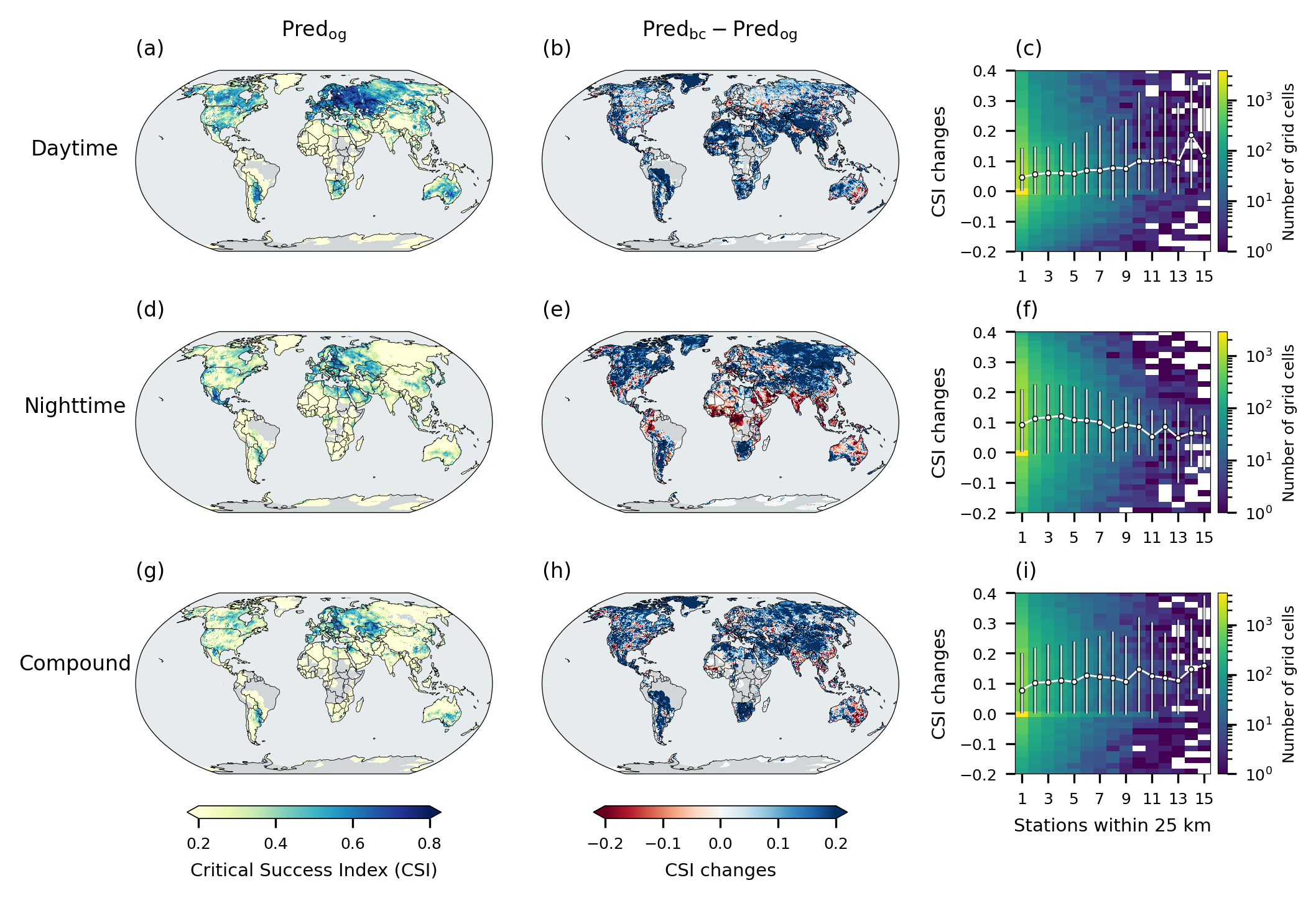}\\
  \caption{Performance of WXFormer forecasts at a one-day lead time on detecting heatwave occurrence during 2020-2025. Detection performance is evaluated using the critical success index (CSI),  defined as the ratio of successful detections to the sum of successful detections, false alarms, and missed events. CSI ranges from 0 to 1, and higher values indicate better detection skill. CSI for the model trained on the original ERA5 reanalysis is shown for (a) daytime, (d) nighttime, and (g) compound heatwaves. Compound heatwaves occur when daytime and nighttime heatwaves coincide. Drak grey land regions indicate grid cells with no GHCNd observations during the evaluation period (2020-2025). Changes in CSI from training with bias-corrected data are shown in (b), (e), and (h), respectively. Dependence of the CSI changes on local station density is shown for (c) daytime, (f) nighttime, and (i) compound heatwaves. Station density is evaluated as the number of GHCNd stations within 25 km of each $0.25^{\circ}$ grid cell. Shading shows the number of grid cells in each bin. White markers show the median CSI change as a function of station count, and vertical bars refer to the interquartile range.}
  \label{fig:hwCSI}
\end{figure}
 \FloatBarrier

 Three types of heatwaves are detected using WXFormer forecasts for 2020-2025 from models trained using original and bias-corrected TMAX and TMIN. Forecasts from the model trained on the original ERA5 reanalysis generally detect heatwaves well over land areas in the Northern Hemisphere and in the Southern Hemisphere mid-latitudes, as shown by the critical success index (CSI) values verified against kriged GHCNd observations (Fig.~\ref{fig:hwCSI}). Compared to daytime heatwaves, nighttime and compound heatwaves are detected less effectively across North America, northern Eurasia, and much of the Southern Hemisphere mid-latitudes with substantial spatial variability. The forecasts’ overall detection skill varies widely across regions. CSI values can exceed 0.9 in North America and Europe, while falling below 0.3 over vast regions. Lower CSI values are primarily associated with frequent missed events, despite high accuracy when detection occurs. This suggests that TMAX and TMIN forecasts from the model trained on the original reanalysis tend to be conservative in identifying heatwaves. The dark grey regions in Fig.~\ref{fig:hwCSI} located in central Africa, northern South America, and Antarctica, lack GHCNd observations of TMAX and TMIN within the 600-km kriging search radius during 2020-2025, so heatwave predictions are not evaluated here.

 Overall, forecasts from the model trained on bias-corrected data show higher detection skill across all three heatwave types (Fig.~\ref{fig:hwCSI}b,e,h), although the magnitude and direction of changes are spatially heterogeneous. The largest improvements occur for nighttime heatwave detection across the mid- to high-latitudes in the Northern Hemisphere and the mid-latitudes in the Southern Hemisphere (Fig.~\ref{fig:hwCSI}e). In contrast, detection performance decreases across the subtropics from North Africa to South Asia due to more missed events. This indicates that the impact of bias correction on heatwave detection is spatially dependent. Training the WXFormer model using bias-corrected TMAX and TMIN generally improves CSI for all three heatwave types (Fig.~\ref{fig:hwCSI}c,f,i), with most grid cells showing CSI increases. CSI improvements tend to be larger in regions with higher station density, although relatively few ERA5 reanalysis grid cells have more than five stations within 25 km (Fig.~\ref{fig:GHCNd}). For grid cells with five nearby stations, median CSI increases are approximately 0.06 for daytime, 0.11 for nighttime, and 0.11 for compound heatwaves, compared to about 0.05, 0.09, and 0.08, respectively, for grid cells with only one nearby station. While CSI gains generally increase with station density, gains for nighttime heatwaves initially increase but decline at higher station densities (Fig.~\ref{fig:hwCSI}f). This decline may partly reflect the greater spatial variability of daily TMIN, which can limit the benefits of denser station coverage. Meanwhile, estimates for higher-density bins are also associated with greater uncertainty because they contain substantially fewer grid cells.

\begin{figure}[!htbp]
 \centering
  \noindent\includegraphics[width=33pc,angle=0]{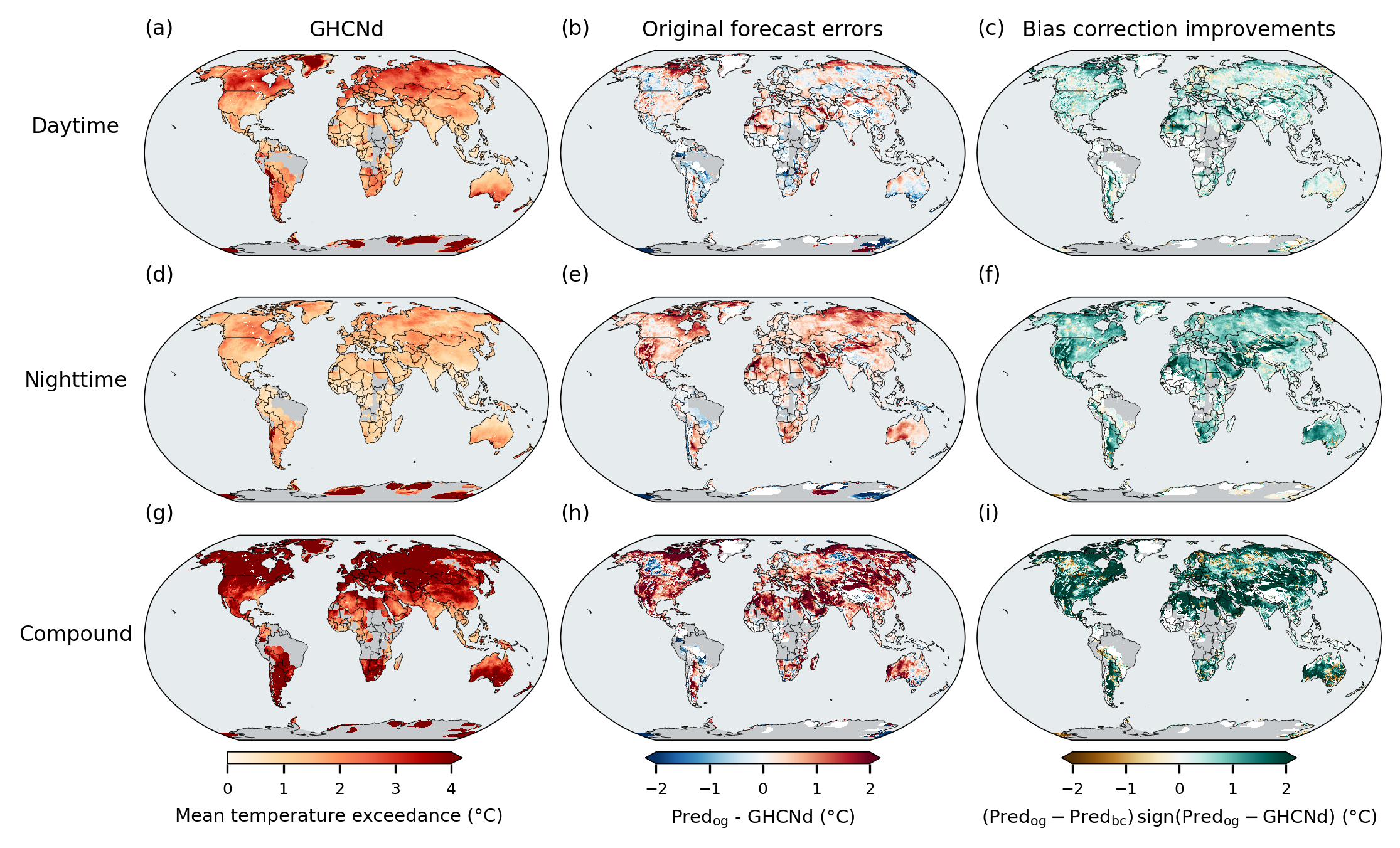}\\
  \caption{Performance of WXFormer forecasts at a one-day lead time in forecasting heatwave intensity during 2020-2025. Heatwave intensity is defined as the accumulated heat exceedance divided by the number of heatwave days at each grid cell. The daily exceedance is measured by TMAX (TMIN) minus its calendar-day threshold of 90th percentile calculated from a 15-day window centered on each calendar day over 1980-2019. The left column shows heatwave intensity from kriged GHCNd observations for (a) daytime, (d) nighttime, and (g) compound heatwaves. Drak grey land regions indicate grid cells with no GHCNd observations during the evaluation period (2020-2025). The middle column shows forecast errors from the WXFormer model trained on the original ERA5 reanalysis. The right column shows the impact of bias correction on the forecasts of heatwave intensity. For an original overestimation (underestimation), decreases (increases) in intensity forecasts due to bias correction indicate a shift toward the observations, and thereby is an improvement denoted by positive values. A change in the opposite direction would be degradation. }
  \label{fig:hwexcess}
\end{figure}

We also evaluate how well the forecasts characterize the average heatwave intensity (Eq.~(\ref{eq:heatintensity})). GHCNd kriged observations show that, on an average heatwave day, daytime and nighttime heatwaves have comparable temperature exceedances. The median daily excess heat is approximately $1.9^{\circ}\text{C}$ for daytime heatwaves (Fig.~\ref{fig:hwexcess}a) and $1.4^{\circ}\text{C}$ for nighttime heatwaves (Fig.~\ref{fig:hwexcess}d). For daytime heatwaves, temperature exceedances are generally more pronounced at northern high-latitudes, while nighttime heatwaves exhibit a more spatially uniform distribution of excess heat. Compound heatwaves are substantially more intense, with a global median daily excess heat of approximately $4.0^{\circ}\text{C}$ (Fig.~\ref{fig:hwexcess}g), reflecting their combined daytime and nighttime heat. 

 \FloatBarrier

In general, forecasts of the WXFormer model trained on original ERA5 reanalysis data tend to underestimate daytime heatwave intensity (Fig.~\ref{fig:hwexcess}b) and overestimate the intensity of nighttime and compound heatwaves (Fig.~\ref{fig:hwexcess}e, h). Forecast errors are smallest for daytime heatwaves and largest for compound heatwaves. Training the model on bias-corrected data mitigates these errors across all three heatwave types, despite differences in the magnitude of original forecast errors. The varying magnitude of improvements due to bias correction largely reflects differences in the original forecast errors, with more substantial improvements for nighttime and compound heatwaves (Fig.~\ref{fig:hwexcess}f, i) and modest improvements for daytime heatwaves (Fig.~\ref{fig:hwexcess}c).

\subsection{Impact of bias correction on AI model representations}
\begin{figure}[!htbp]
 \centering
  \noindent\includegraphics[width=33pc,angle=0]{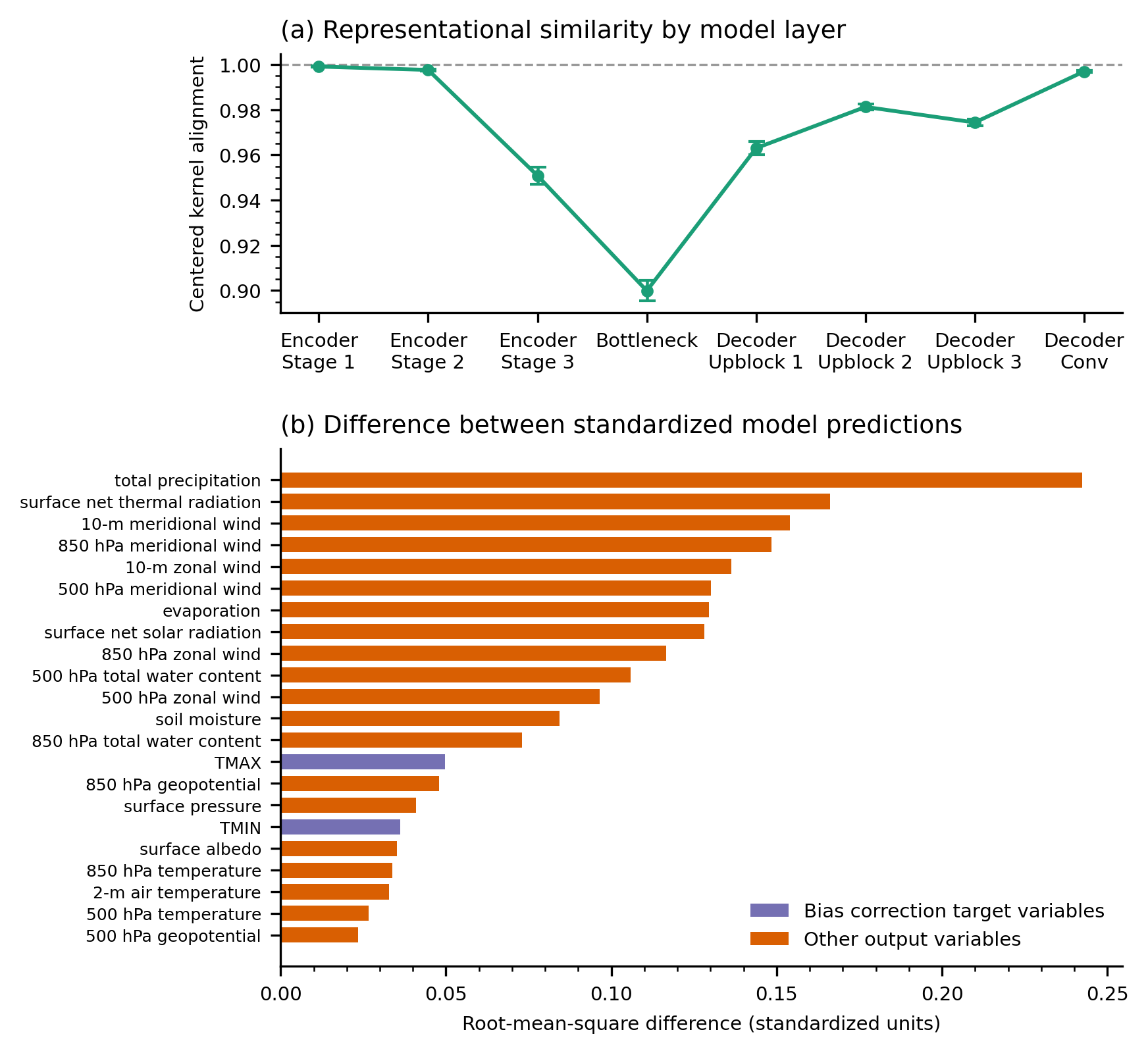}\\
  \caption{(a) Centered kernel alignment (CKA) between the two WXFormer models trained on original and bias-corrected data. CKA is calculated for each encoder and decoder layer (see Fig.~\ref{fig:modelarchi} for more details of the model architecture) to quantify the discrepancy between the internal representations learned by the two models. CKA ranges from 0 to 1, with 0 indicating no linear relationship and 1 indicating identical representations. For each layer, CKA values are derived from model activations using 500 examples in the testing dataset as inputs. Markers refer to the mean CKA values, and error bars denote one standard deviation. (b) Root-mean-square difference (RMSD) between predictions from models trained on the original and bias-corrected data, using the same 500 examples from the testing dataset. The two models have the same architecture and differ only in their training data. Differences are calculated in standardized (z-score) space, as used during the model training, allowing direct comparison across variables with different units and magnitudes. Variables are ordered by decreasing RMSD.}
  \label{fig:biasrepresent}
\end{figure}

Beyond improvements in forecast performance, bias correction may also affect how learned features are represented within the model. We use CKA \citep{Kornblith2019}, an explainable AI technique, to compare the internal representations learned by two WXFormer models. The two models are trained using identical model architecture, hyperparameters, and training epochs, differing only in whether bias correction is applied to TMAX and TMIN in the training data. Results show that even this single difference can lead to measurable changes in the model's internal representations (Fig.~\ref{fig:biasrepresent}).

Representations of the two models agree almost perfectly in the first two encoder layers, diverge toward deeper encoder layers, then gradually converge again as the spatial scale of forecasts is reconstructed (Fig.~\ref{fig:biasrepresent}a). This suggests that bias correction can affect the model's internal representations particularly in deeper layers, where input features are transformed into more abstract and compressed representations. These changes in the model’s internal representations offer insight into how bias correction may have improved AI-based forecasts of TMAX and TMIN, and consequently heatwave occurrence and intensity.

 Although bias correction is applied only to TMAX and TMIN, its influence on model predictions extends across all output variables. Figure ~\ref{fig:biasrepresent}b  shows the root-mean-square difference (RMSD) between the two models’ predictions for standardized output variables. A larger RMSD indicates that training with bias-corrected TMAX and TMIN leads to greater changes in the model’s predictions for that variable, relative to its typical variability. Nevertheless, these changes are small relative to the corresponding variability, with RMSD values generally below 0.3. The largest differences occur for total precipitation, followed by several variables related to radiation, wind, and moisture. In contrast, TMAX and TMIN fall in the lower half of the RMSD ranking, despite being the direct targets of bias correction. This indicates that bias correction to TMAX and TMIN in the training data propagates beyond the corrected variables themselves and produces comparatively larger differences across a broad set of atmospheric and surface variables.

 \FloatBarrier

\section{Discussion}
Our results show substantial data biases in ERA5 reanalysis of daily surface temperature extremes that are key variables for heatwave detection and characterization. These data biases exhibit strong spatial and seasonal variability and generally underestimate the magnitude of temperature extremes, with a stronger cool bias in daily TMAX during summer and a stronger warm bias in daily TMIN during winter (Figs.~\ref{fig:biasmap}-~\ref{fig:biaschart}). Bias correction can effectively reduce the detected biases in TMAX and TMIN, with improvements that vary with latitude (Fig.~\ref{fig:biascomp}-~\ref{fig:zonalME}). The improvements in TMAX and TMIN due to bias correction persist into subseasonal-to-seasonal forecast lead times (Fig.~\ref{fig:forecastTMXMN}), and lead to more reliable and accurate AI forecasts of heatwave occurrence and intensity (Figs.~\ref{fig:hwCSI}-~\ref{fig:hwexcess}). Compared to conventional NWP systems, AIWP models are data-driven and therefore can inherit potential biases in the training data. Our findings highlight the importance of identifying and correcting biases in the training data, including reanalysis products that are widely used for AIWP development \citep{Pathak2022, Chen2023, Lam2023, Lang2024}, to improve the accuracy and reliability of downstream AI-based forecasts. Complementary to bias correction of the training data, AI model architectures that directly take observations as input may provide another pathway to reduce the influence of data biases on AIWP systems \citep{rasp2026}.

Bias correction applied to only two of the twenty-two input variables produces noticeable changes in the model’s internal representations, particularly in deeper network layers (Fig.~\ref{fig:biasrepresent}). These changes in learned representations likely contribute to the improved forecasts of TMAX and TMIN (Fig.~\ref{fig:forecastTMXMN}), and consequently heatwaves (Figs.~\ref{fig:hwCSI}-~\ref{fig:hwexcess}). The two models trained on original and bias-corrected data show differences in forecasts of total precipitation, surface net thermal and solar radiation, near-surface and upper-air winds, in addition to TMAX and TMIN. These differences suggest that bias correction affects not only the forecasts of TMAX and TMIN, but also how the model may represent processes that govern the dynamics of surface temperature extremes. In particular, changes in the output variables shown in Fig.~\ref{fig:biasrepresent} are consistent with the mechanisms identified by \citet{Wu2023}, which suggests that high TMAX is associated with increased surface net solar radiation under clear and dry conditions, while TMIN is often linked to increased humidity and enhanced surface thermal radiation from clouds at night. Beyond consistency with the previous study \citep{Wu2023}, our results for upper-air and 10-m winds further suggest contributions from large-scale advection and near-surface turbulent exchanges to surface temperature extremes and heatwave development.

GHCNd observations interpolated onto ERA5 grids using kriging are used as the reference data for bias detection and correction in this study. The uncertainty of kriged estimates varies with the spatial density of GHCNd stations (Fig.~\ref{fig:GHCNd}). In general, kriging uncertainty is larger in regions with sparse stations, such as Greenland, the Tibetan Plateau, the Andes, northern and central Africa, and Antarctica, while uncertainty tends to be lower in regions with denser station coverage, such as North America, Europe, and southeastern Australia. Limited observational coverage has been identified as an important constraint on the detection of extreme weather events including heatwaves \citep{Otto2020}. Our results provide specific evidence of this pattern, showing stronger biases in regions with sparse station coverage (Figs.~\ref{fig:biasmap} and ~\ref{fig:GHCNd}). Bias correction reduces temperature biases most strongly in regions with largest initial errors, where station coverage is also sparse (Fig.~\ref{fig:zonalME}). In contrast to this pattern, larger improvements in heatwave forecasts after bias correction tend to be larger in regions with denser station coverage, particularly for nighttime and compound heatwaves (Figs.~\ref{fig:hwCSI}-~\ref{fig:hwexcess}). This spatial pattern is consistent with the findings of \citet{Mozaffari2026}, which suggests that AIWP forecast quality reflects the uneven spatial coverage of the underlying observational networks. These results indicate that, despite bias-aware preparation of training data, the AIWP model can still struggle to achieve uniform improvements in heatwave prediction skill across global land regions. The larger predictive skill gains in densely observed regions may further reinforce existing spatial disparities in forecast performance, leaving sparsely observed regions with relatively limited benefits from bias correction.

Taken together, our findings suggest a potential pathway through which inequalities in observational coverage can propagate into AIWP forecast performance. Regions with sparse observations have larger uncertainty in understanding and forecasting environmental variables, which can in turn limit the forecast improvements achieved through bias correction. As a result, disparities in forecast accuracy and reliability between regions with sparse and dense observational coverage may persist or even widen. \citet{Olivetti2025} find that wealthier and more densely populated regions experience larger data-driven forecast improvements. Our findings provide new insights into these disparities by showing that the benefits of bias correction on AI-based forecasts are also spatially uneven, with improvements from bias correction generally larger in densely observed regions. Therefore, bias correction alone is unlikely to resolve spatial inequalities originating from uneven observational coverage. Reducing these disparities will require going beyond traditional bias correction through efforts to sustain and expand monitoring networks in regions with limited observational coverage, integrate multiple observational sources, and explicitly consider spatial fairness in the development of AI forecasting systems.

%

%

\clearpage
\acknowledgments
YX, AM, and AB were supported by the National Science Foundation (NSF) grants \#2418577 and \#2019758. YR was supported by NOAA through the Cooperative Institute for Satellite Earth System Studies under Cooperative Agreement NA24NESX432C0001T101. The computing for this project was performed at the OU Supercomputing Center for Education \& Research (OSCER) at the University of Oklahoma (OU). We thank Dr. David John Gagne and Dr. John Schreck at NSF NCAR, as well as Dr. Stuart Edris at OU, for their valuable suggestions and assistance with CREDIT installation and implementation.

%
%
\datastatement
ERA5 reanalysis data were obtained via the Google Cloud Analysis-Ready, Cloud Optimized (ARCO) ERA5 publicly available archive \href{https://github.com/google-research/arco-era5}{https://github.com/google-research/arco-era5}. GHCNd data were obtained via NCEI  web portal \href{https://www.ncei.noaa.gov/data/global-historical-climatology-network-daily/}{https://www.ncei.noaa.gov/data/global-historical-climatology-network-daily/}. The code used to process data and produce figures in this study is available at \url{https://github.com/YXIE1010/biascorr-heatwave}.

%
\clearpage
\appendix




\appendixtitle{Additional information on Data and Methods}

%
 \subsection{Distribution of GHCNd stations}
 \begin{figure}[!htbp]
 \centering
  \noindent\includegraphics[width=33pc,angle=0]{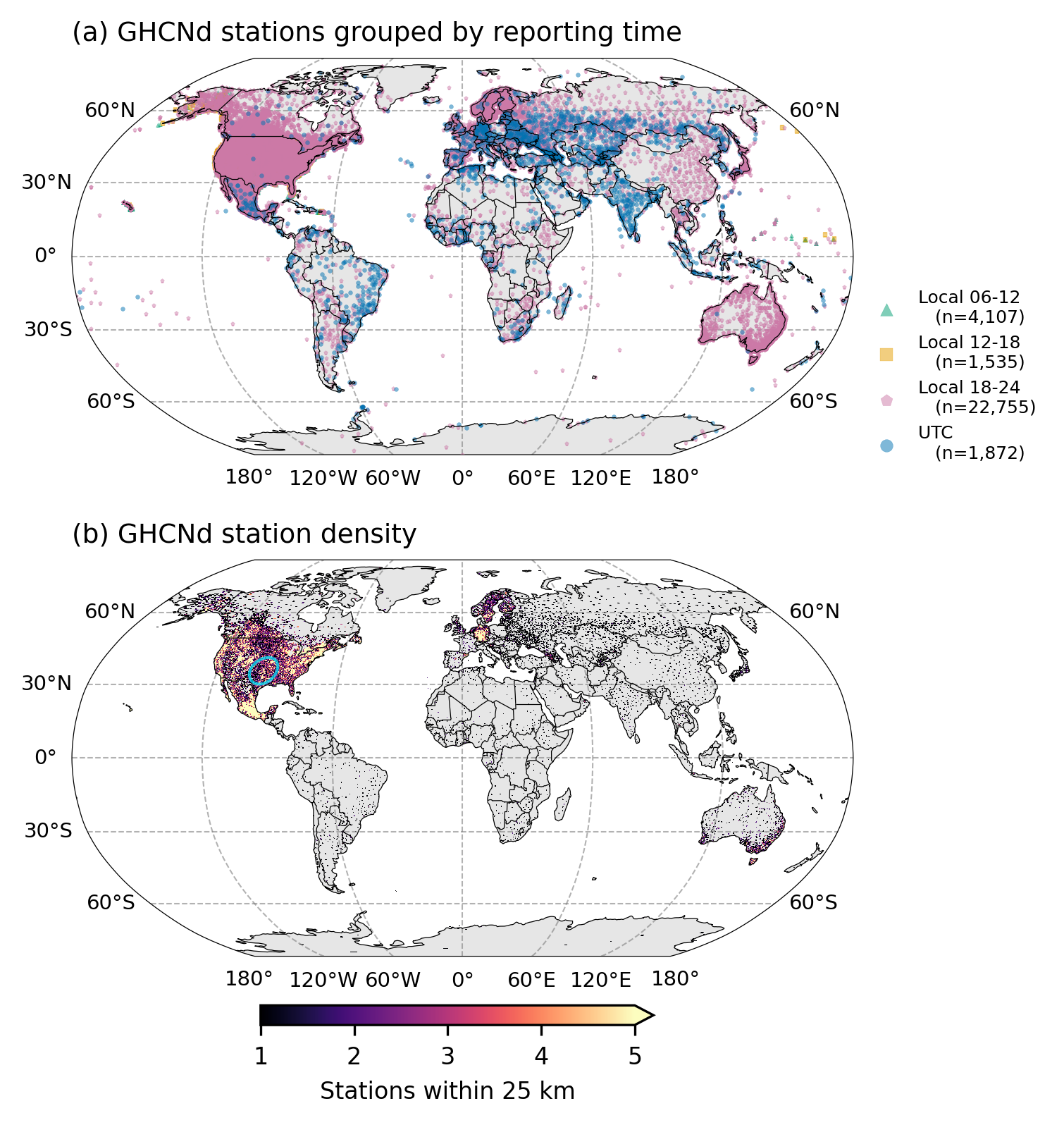}\\
  \caption{(a) Geolocation of GHCNd stations of which daily maximum (TMAX) and minimum (TMIN) temperature observations are used in this study. Stations are grouped by reporting conventions, e.g., local morning, afternoon, evening, or UTC, as indicated by different markers. (b) GHCNd station density, measured as the number of stations within 25~km of each ERA5 $0.25^{\circ}$ grid cell. The blue circle shows an example kriging footprint with a 600-km search radius.}
  \label{fig:GHCNd}
\end{figure}
 \FloatBarrier

 \subsection{Bias correction formulations}
 \label{app:bc}
Let $\mathbf{x}_m(t) = [x_{m,1}(t), \dots, x_{m,d}(t)]$ denote the $d$ model
(ERA5) variables on day $t$ and $\mathbf{x}_o(t)$ the corresponding GHCNd
observations; here $d = 2$ (TMAX and the log-transformed daily temperature
range). $F_{m,v}$ and $F_{o,v}$ are the marginal cumulative distribution
functions (CDFs) of variable $v$, with subscripts $c$ and $p$ denoting the
calibration and application periods. $x^{*}_{v}$ denotes a marginally
corrected value, $r_{o,v}(t)$ the rank of $x_{o,v}(t)$ within its time series,
and $x^{*}_{v,(k)}$ the $k$-th smallest corrected value of variable $v$.

\paragraph{CDF-t \citep{Michelangeli2009}.}
The observed CDF in the application period is estimated from the change in
the model CDF between periods,
\begin{equation}
  F_{o,p,v}(x) = F_{o,c,v}\!\left( F^{-1}_{m,c,v}\!\left( F_{m,p,v}(x) \right) \right),
\end{equation}
and each value is corrected by quantile--quantile mapping,
\begin{equation}
  x^{*}_{v}(t) = F^{-1}_{o,p,v}\!\left( F_{m,p,v}\big(x_{m,v}(t)\big) \right).
\end{equation}
Each variable is corrected independently. In our case, the calibration and application periods coincide. Therefore, Eq.~(A1) reduces to $F_{o,p,v} = F_{o,c,v}$ and CDF-t is equivalent to empirical quantile mapping.

\paragraph{EC-BC \citep{VracFriederichs2015}.}
The joint distribution is
$F(x_1,\dots,x_d) = C\big(F_1(x_1),\dots,F_d(x_d)\big)$, where $C$ is a
copula describing the dependence structure. EC-BC first applies CDF-t to
each variable (Eq.~A2), then imposes the observed empirical copula $C_o$ by
reordering the corrected values to match the observed rank structure:
\begin{equation}
  \hat{x}_{v}(t) = x^{*}_{v,\left( r_{o,v}(t) \right)}, \qquad v = 1,\dots,d.
\end{equation}

\paragraph{R2D2 \citep{Vrac2018}.}
After CDF-t correction of each variable, one reference variable (TMAX)
retains the model's rank chronology. For each day $t$, an observed day
$t^{\star}$ is selected whose reference-variable rank matches that of the model,
\begin{equation}
  t^{\star} = \arg\min_{t'} \left| r_{o,\mathrm{ref}}(t') - r_{m,\mathrm{ref}}(t) \right|,
\end{equation}
and the observed ranks of the remaining variables on $t^{\star}$ are used to
reorder the corrected values,
\begin{equation}
  \hat{x}_{v}(t) = x^{*}_{v,\left( r_{o,v}(t^{\star}) \right)}, \qquad v \neq \mathrm{ref}.
\end{equation}
Multiple candidate days are resolved by random sampling, which can
produce multiple realizations.

\paragraph{MBCn \citep{Cannon2018}.}
Let $\mathbf{X}_m$ and $\mathbf{X}_o$ be the $n \times d$ matrices of model and
observed data. At iteration $j$, both are rotated by a random orthogonal
matrix $\mathbf{R}^{[j]}$, each rotated dimension is corrected by a univariate
quantile mapping $\mathcal{Q}$ and the result is rotated back:
\begin{equation}
  \mathbf{X}_m^{[j+1]} = \mathcal{Q}\!\left( \mathbf{X}_m^{[j]} \mathbf{R}^{[j]} \,\middle|\, \mathbf{X}_o \mathbf{R}^{[j]} \right) \left( \mathbf{R}^{[j]} \right)^{-1}.
\end{equation}
Iterations continue until the multivariate distribution of the corrected
data stops getting closer to that of the observations, measured by the energy
distance \citep{Cannon2018}. Specifically, iterations stop when the energy distance has not improved for 10 consecutive iterations, with a minimum of 20 and a maximum of 100 iterations. The univariate-corrected values are then reordered to the rank structure of the final iterate, so the marginals and the multivariate dependence are corrected jointly.

\paragraph{TSMBC \citep{Robin2021}.}
TSMBC extends MBCn to correct day-to-day (lag-1) dependence. Each day's
variables are paired with those of the following day,
\begin{equation}
  \mathbf{y}(t) = \left[ \mathbf{x}(t), \mathbf{x}(t+1) \right],
\end{equation}
and MBCn is applied to these paired vectors, so the correction accounts for
the relationship between consecutive days as well as between variables.
The corrected daily series is then reconstructed from the corrected pairs.
The same convergence criterion as for MBCn is used.

\paragraph{Daily temperature range transform.}
To guarantee TMAX $\geq$ TMIN, correction is applied to TMAX and
$\ln(\mathrm{TMAX} - \mathrm{TMIN})$, and TMIN is recovered as
$\mathrm{TMIN} = \mathrm{TMAX} - \exp(\widehat{\ln \mathrm{DTR}})$.

\clearpage
 \subsection{Model variables}
 
 \begin{table}[!htbp]
 \centering
 \caption{Variables used to develop the WXFormer model.}
 \label{tab:model_variables}
 \Large
 \renewcommand{\arraystretch}{1.4}
 \setlength{\tabcolsep}{12pt}
 \begin{tabular}{llll}
 \toprule
 \textbf{Category} &
 \textbf{Abbreviation} &
 \textbf{Name} &
 \textbf{Information} \\
 \midrule

 \multirow{13}{*}{Prognostic}
 & $u$    & Zonal wind component              & 500 and 850 hPa \\
 & $v$    & Meridional wind component         & 500 and 850 hPa \\
 & $z$    & Geopotential                      & 500 and 850 hPa \\
 & $T$    & Air temperature                   & 500 and 850 hPa \\
 & $q_t$  & Total water specific humidity     & 500 and 850 hPa \\
 & sp     & Surface pressure                  & Single level \\
 & t2m    & 2-m air temperature               & Single level \\
 & tmax   & Maximum 2-m air temperature       & Single level \\
 & tmin   & Minimum 2-m air temperature       & Single level \\
 & u10    & 10-m zonal wind component         & Single level \\
 & v10    & 10-m meridional wind component    & Single level \\
 & sm     & Soil moisture                     & Single level \\
 & alb    & Surface albedo                    & Single level \\
 \midrule

 \multirow{2}{*}{Forcing}
 & SST    & Sea-surface temperature                    & Dynamic forcing \\
 & TISR   & Top-of-atmosphere incident solar radiation & Periodic forcing \\
 \midrule

 \multirow{4}{*}{Diagnostic}
 & SSR    & Surface net solar radiation       & --- \\
 & STR    & Surface net thermal radiation     & --- \\
 & TP     & Total precipitation               & --- \\
 & EVAP   & Evaporation                       & --- \\
 \midrule

 \multirow{2}{*}{Static}
 & LSM    & Land--sea mask                    & --- \\
 & ZSF    & Surface geopotential / Orography             & --- \\

 \bottomrule
 \end{tabular}

 \vspace{0.5em}
 \end{table}
 \FloatBarrier

 \subsection{Hyperparameter tuning}
 \begin{table}[h]
    \caption{Hyperparameters tuned for the AIWP model}
    \label{tab:hyperparams}
    \centering
    \Large
    \begin{tabular}{l l c}
    \hline
    Hyperparameter & Values searched & Selected \\
    \hline
    Learning rate          & $10^{-5}$, $5\times10^{-5}$, $10^{-4}$, $10^{-3}$, $10^{-2}$ & $10^{-2}$ \\
    Weight decay           & 0, $10^{-5}$, $10^{-4}$, $10^{-3}$, $10^{-2}$               & $10^{-2}$ \\
    Attention dropout      & 0, 0.05, 0.1, 0.15, 0.2                                     & 0 \\
    Feed-forward dropout   & 0, 0.05, 0.1, 0.15, 0.2                                     & 0.1 \\
    \hline
    \end{tabular}
    \end{table}

\clearpage
 \subsection{Model architecture}
 \begin{figure}[!htbp]
 \centering
  \noindent\includegraphics[width=33pc,angle=0]{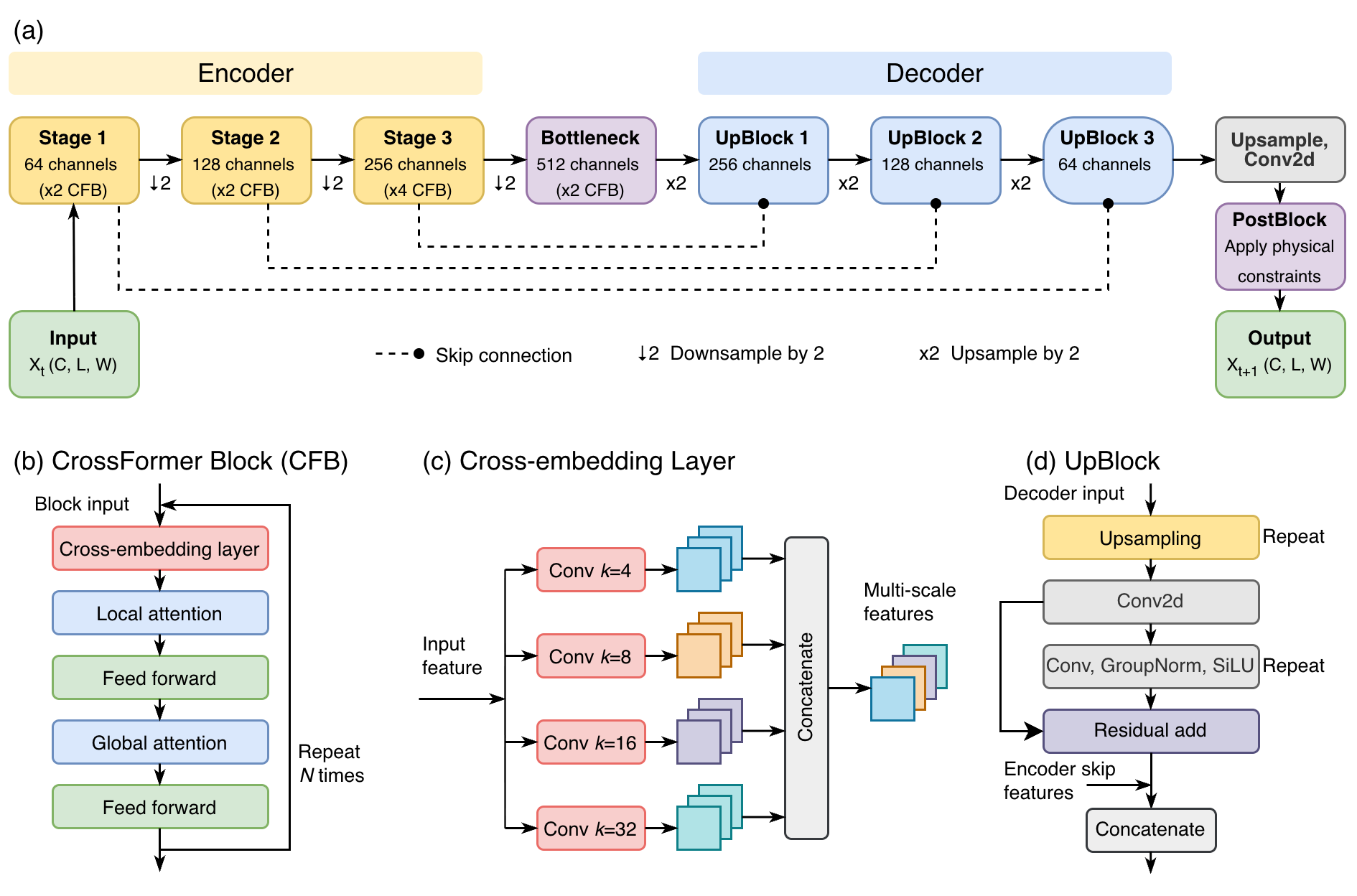}\\
  \caption{(a) Overview of the WXFormer model architecture that consists of a U-Net-style structure and incorporates CrossFormer backbone encoder stages. (b) Structure of the CrossFormer Block (CFB) that alternates local (short-distance) and global (long-distance) attention with feed-forward layers and is repeated within each encoder stage. (c) The Cross-embedding layer at the start of each CFB that builds multi-scale features by concatenating convolutions of different kernel sizes. (d) Structure of the UpBlock in decoder layers that upsamples features and combines them with corresponding encoder features via skip connection.}
  \label{fig:modelarchi}
\end{figure}
 \FloatBarrier


\clearpage
\bibliographystyle{ametsocV6}
\bibliography{references}

\end{document}